%% file: sw-tune-arxiv.tex
\documentclass{article} 
\usepackage{iclr2027_conference,times}

\input{math_commands.tex}

\usepackage{hyperref}
\usepackage{url}
\usepackage{amssymb}
\usepackage{booktabs}
\usepackage{graphicx}
\usepackage{subcaption}
\usepackage{enumitem}
\usepackage{multirow}
\usepackage{xcolor}

\title{Shallow-Wide Fine-Tuning for Continual Learning with Pre-Trained Models}

\author{
    Aojun Lu\textsuperscript{1} \quad 
    Tao Feng\textsuperscript{2} \quad 
    Yanan Sun\textsuperscript{1} \thanks{Corresponding author: ysun@scu.edu.cn} \\
    \textsuperscript{1} Sichuan University \quad
    \textsuperscript{2} Tsinghua University \quad \\
}

\iclrfinalcopy
\begin{document}

\maketitle

\begin{abstract}
Full fine-tuning of Pre-Trained Models (PTMs) on continually arriving downstream tasks often leads to catastrophic forgetting. Existing PTM-based Continual Learning (CL) methods typically freeze the backbone and attach auxiliary modules to preserve previously learned knowledge. However, frozen representations limit plasticity under large distribution shifts, and auxiliary modules incur additional inference overhead. To address these limitations, we propose Shallow-Wide Fine-Tuning (\textbf{SW-Tune}), which enables stable backbone updates without any auxiliary components. Inspired by the empirical insight that shallow-and-wide architectures exhibit inherently greater resilience to forgetting than deep-and-narrow ones, SW-Tune introduces a principled optimization framework that modulates the gradient subspace of a deep PTM to emulate shallow-and-wide learning dynamics without physical architectural changes. Specifically, \textit{periodic block freezing} restricts trainable parameters to an equidistant, sparse subset of blocks, functionally reducing the effective trainable depth. Simultaneously, \textit{gradient spectral flattening} regularizes the singular-value spectrum of layer-wise gradients, compelling parameter updates to span a broader orthogonal subspace, thereby expanding the effective capacity width. Extensive experiments demonstrate that SW-Tune outperforms existing PTM-based CL methods while introducing no additional inference overhead. Code is available at \url{https://github.com/byyx666/SW-Tune}.
\end{abstract}

\section{Introduction}
\label{sec:intro}

The paradigm of pre-training on large-scale data followed by fine-tuning on downstream tasks has revolutionized modern machine learning~\citep{alaparthi2020bidirectional,dosovitskiy2020image,achiam2023gpt,lu2026does}. However, its success is built upon the assumption of static data distributions and fixed label spaces. In real-world scenarios, data arrive sequentially and new classes may emerge over time. When a Pre-Trained Model (PTM) is directly updated on each incoming task, it suffers from catastrophic forgetting, i.e., the severe and often irreversible degradation of previously learned knowledge~\citep{zhang2023slca,zhou2024revisiting}. This necessitates a careful balance between acquiring new knowledge (\textit{plasticity}) and retaining what has already been learned (\textit{stability}), giving rise to the study of PTM-based Continual Learning (CL)~\citep{zhou2024continual}.

A central finding in this domain is that fine-tuning the entire backbone risks corrupting the general-purpose representations acquired during pre-training, which in turn undermines the model's capacity to adapt to new downstream tasks~\citep{zhou2024revisiting}. To preserve these transferable representations, existing PTM-based CL methods typically freeze the backbone and introduce lightweight trainable modules to absorb task-specific information~\citep{zhou2024continual}. For instance, L2P~\citep{wang2022learning} and DualPrompt~\citep{wang2022dualprompt} prepend learnable prompts to the input, whereas SSIAT~\citep{tan2024semantically} and TUNA~\citep{wang2025integrating} attach adapter modules to intermediate layers. Although such freezing-based strategies effectively preserve stability, their plasticity is inherently bounded by the frozen backbone, particularly when downstream distributions deviate substantially from the pre-training domain~\citep{lu2026adapt}. Moreover, the auxiliary modules are typically retained at inference time, incurring non-trivial computational overhead.

To address these limitations, we investigate whether the backbone itself can be updated stably during CL, thereby achieving high plasticity without introducing extra inference overhead. We examine this question through the lens of network architecture, a factor that has been shown to fundamentally influence forgetting behavior. Specifically, shallow-and-wide architectures have been shown, both theoretically and empirically, to exhibit greater resilience to forgetting than their deep-and-narrow counterparts~\citep{mirzadeh2022wide,lu2024revisiting,DualArch_Lu_ICML2025}. This insight suggests that a deep PTM could be fine-tuned stably if its optimization process were modulated to mimic the effective behavior of a shallow-and-wide architecture. Since the physical architecture of a PTM cannot be altered, we propose to replicate this favorable configuration directly within the optimization subspace.

To this end, we propose Shallow-Wide Fine-Tuning (\textbf{SW-Tune}), a framework comprising two complementary components that target the respective geometric dimensions. To reduce the effective depth, \textit{Periodic Block Freezing} (PBF) keeps only a periodically distributed subset of blocks trainable while freezing the rest. By treating the frozen blocks as fixed transformations, PBF restricts parameter updates to discrete layers, functionally compressing the optimization path and reducing the effective trainable depth. To increase the effective width, \textit{Gradient Spectral Flattening} (GSF) flattens the singular-value spectrum of each linear layer's gradient. Standard fine-tuning often suffers from gradient collapse into a few dominant singular directions (i.e., low-rank updates), which restricts the model's capacity to a narrow subspace. By preventing this collapse, GSF forces updates to span the layer's full orthogonal subspace, expanding the effective capacity width. By combining these two components, SW-Tune enables the PTM to function as an effectively shallower and wider network, achieving a superior stability--plasticity trade-off without relying on auxiliary modules.

Our contributions are as follows:
\begin{itemize}[
    topsep=0pt,
    partopsep=0pt,
    itemsep=3pt,
    parsep=0pt,
    leftmargin=*,
]
    \item We introduce a novel perspective on PTM-based CL, showing that a shallow-and-wide optimization subspace inherently mitigates catastrophic forgetting without auxiliary modules.

    \item We propose SW-Tune, a fine-tuning framework that reshapes the PTMs' optimization subspace by equivalently reducing depth and expanding width, yielding a superior stability--plasticity trade-off.
    
    \item Extensive experiments demonstrate that SW-Tune outperforms existing state-of-the-art CL methods on challenging benchmarks while maintaining the PTM's original inference efficiency.
\end{itemize}

\section{Related Work}
\label{sec:related}

\textbf{Continual Learning (CL).}
CL aims to enable neural networks to learn from sequentially arriving tasks without catastrophic forgetting~\citep{masana2022class,van2022three,wang2024comprehensive}. Prior CL research has largely followed three main paradigms. Replay-based methods retain a subset of previous data in a memory buffer and replay it to approximate old data distributions~\citep{aljundi2019gradient, liu2020mnemonics, iscen2020memory, zhao2021memory}. Regularization-based methods introduce penalty terms that constrain model updates when learning new tasks~\citep{kirkpatrick2017overcoming, zenke2017continual, li2017learning, rebuffi2017icarl, feng2022overcoming}. Parameter-isolation methods allocate task-specific parameter subspaces within the network for each new task~\citep{kang2022forget, konishi2023parameter, yan2021dynamically, zhou2023model}. Beyond these paradigms, recent studies also mitigate forgetting at the optimizer level~\citep{bian2024make,zeroflow,li2026c,li2026faster}.

\textbf{Pre-Trained Model-based CL.}
With the advent of powerful PTMs such as ViTs~\citep{dosovitskiy2020image}, CLIP~\citep{thengane2022continualclip}, and multimodal large language models, research attention has increasingly shifted toward PTM-based CL~\citep{zhou2024continual, zhao2025mllm}. Despite a few efforts to fine-tune the entire PTM backbone~\citep{zhang2023slca}, the prevailing practice is to freeze the backbone and learn lightweight auxiliary modules for adaptation to new tasks. Prompt-based methods, for instance, maintain a dynamic pool of prompt tokens to guide the model across sequentially arriving tasks, as exemplified by L2P~\citep{wang2022learning}, DualPrompt~\citep{wang2022dualprompt}, and CODA-Prompt~\citep{smith2023coda}. Adapter-based methods follow a similar philosophy but replace prompts with dedicated adapter layers, e.g., EASE~\citep{zhou2024expandable}, InfLoRA~\citep{liang2024inflora}, SSIAT~\citep{tan2024semantically}, MOS~\citep{sun2025mos}, and TUNA~\citep{wang2025integrating}. RanPAC~\citep{mcdonnell2024ranpac} inserts an additional random projection layer before the classifier to map pretrained features into a higher-dimensional, more linearly separable space. In addition, several parallel works aim to serve as plug-and-play components that can be combined with prompt- and adapter-tuning methods to improve performance, for example by introducing prototype-based classifiers~\citep{zhou2024revisiting} or by introducing an adaptation stage prior to the core continual learning process~\citep{lu2026adapt}. However, these auxiliary modules introduce extra inference overhead, and the frozen backbone severely limits representational flexibility under large domain shifts. In this work, we demonstrate that fine-tuning the backbone with tailored strategies can simultaneously overcome both limitations.

\textbf{Network Architecture for CL.}
Beyond parameter-level strategies, the interplay between network architecture and CL has drawn growing attention~\citep{pham2022continual,mirzadeh2022architecture}. In particular, prior studies~\citep{mirzadeh2022wide,lu2024revisiting,DualArch_Lu_ICML2025} have empirically demonstrated that wider, shallower networks consistently suffer less catastrophic forgetting than their deeper, narrower counterparts with equivalent parameter budgets. Inspired by this insight, our method algorithmically emulates the characteristics of wide, shallow networks through tailored optimization. Crucially, this avoids explicit architectural modifications, making our approach directly applicable to PTM-based CL, where the backbone structure is typically fixed.

\textbf{Null-Space and Gradient Projection for CL.}
Several CL methods mitigate forgetting by restricting parameter updates to subspaces orthogonal to prior tasks~\citep{farajtabar2020orthogonal,lin2022trgp}. GPM~\citep{saha2021gradient} maintains explicit bases of historical activation subspaces to project out conflicting gradient components, while Adam-NSCL~\citep{wang2021training} uses uncentered feature covariances to constrain updates within the approximate null space of past inputs. Although effective for stability, these methods must persistently store historical bases or covariances and enforce hard projections that can limit plasticity. In contrast, GSF requires no historical projection state and redistributes update energy across more singular directions to reduce overlap with old-task features while preserving plasticity.

\section{Preliminaries}
\label{sec:prelim}
This paper focuses on the exemplar-free class-incremental learning setting~\citep{van2022three}, where a model sequentially learns from a stream of $T$ disjoint tasks $\{\mathcal{T}_1, \mathcal{T}_2, \dots, \mathcal{T}_T\}$. For each task $\mathcal{T}_t$, the model is trained exclusively on its corresponding dataset $\mathcal{D}_t = \{(\mathbf{x}_i^t, y_i^t)\}_{i=1}^{N_t}$ with label space $\mathcal{Y}_t$. Crucially, the label spaces are mutually disjoint ($\mathcal{Y}_t \cap \mathcal{Y}_{t'} = \emptyset$ for $t \neq t'$), and no task identifiers are provided during inference. After learning tasks up to stage $t$, the model must generalize to the accumulated label space $\mathcal{Y}_{1:t} = \bigcup_{j=1}^{t} \mathcal{Y}_j$ by evaluating on the union of all past test sets $\bigcup_{j=1}^{t} \mathcal{D}_j^{\mathrm{test}}$. The objective is to learn a unified classifier $f: \mathcal{X} \rightarrow \mathcal{Y}_{1:t}$ that minimizes the expected classification error over all seen classes:
\begin{equation}
    f^* = \arg\min_{f \in \mathcal{H}} \mathbb{E}_{(\mathbf{x}, y) \sim \bigcup_{j=1}^{t} \mathcal{D}_j^{\mathrm{test}}} \mathbb{I}(y \neq f(\mathbf{x})),
\end{equation}
where $\mathcal{H}$ denotes the hypothesis space and $\mathbb{I}(\cdot)$ is the indicator function. Following recent PTM-based CL methods~\citep{smith2023coda,sun2025mos}, we initialize $f$ using a pre-trained ViT. The model is decomposed as $f(\mathbf{x}) = W^\top \phi(\mathbf{x})$, where $\phi: \mathbb{R}^D \rightarrow \mathbb{R}^d$ is the feature extractor consisting of $L$ stacked Transformer blocks, and $W$ is the classification head. The feature extractor $\phi$ maps the input to a $d$-dimensional representation using the $[\text{CLS}]$ token from the final block. To accommodate new classes, the classification head dynamically expands at each stage $t$, maintaining a weight matrix $W \in \mathbb{R}^{d \times |\mathcal{Y}_{1:t}|}$ that spans the accumulated label space $\mathcal{Y}_{1:t}$ and ultimately reaches a final dimension of $d \times |\mathcal{Y}_{1:T}|$ after all $T$ tasks.

\section{Shallow-Wide Fine-Tuning (SW-Tune)}
\label{sec:method}

Existing PTM-based CL methods preserve stability by freezing the backbone and attaching auxiliary modules, but this design inherently caps plasticity and adds inference overhead. In this section, we present SW-Tune, a fine-tuning framework that directly adapts the backbone without auxiliary modules while remaining resilient to catastrophic forgetting.

\begin{figure}[ht]
\centering
\vspace{-4pt}
\includegraphics[width=\textwidth]{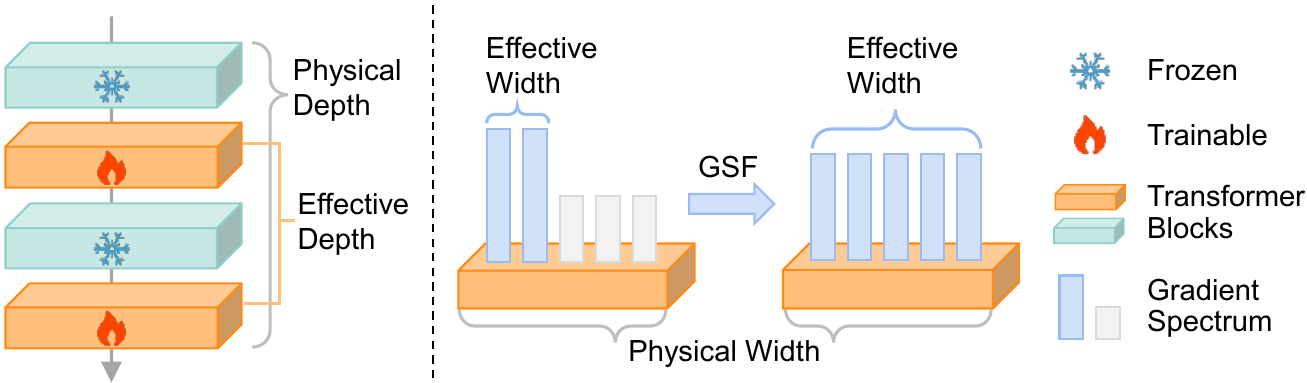}
\vspace{-8pt}
\caption{Illustration of the SW-Tune framework. \textbf{Left:} PBF freezes a subset of Transformer blocks, yielding a smaller \textit{Effective Depth} than the \textit{Physical Depth}. \textbf{Right:} GSF flattens the gradient spectrum so that updates engage a broader orthogonal subspace, thereby increasing the \textit{Effective Width}.}
\vspace{-4pt}
\label{fig:method}
\end{figure}

The key insight behind SW-Tune is that shallow-and-wide architectures are more resistant to forgetting than deep-and-narrow ones~\citep{mirzadeh2022wide,lu2024revisiting,DualArch_Lu_ICML2025}. Although the physical architecture of a PTM is fixed, we can modulate its optimization process so that the effective training dynamics resemble those of a shallower and wider network. SW-Tune achieves this through two complementary strategies, illustrated in Figure~\ref{fig:method}. Specifically, PBF reduces the \textit{effective depth} (i.e., the number of layers whose parameters receive gradient updates) by training only a periodically selected subset of Transformer blocks while freezing the rest. GSF expands the \textit{effective width} (i.e., the effective rank of the gradient spectrum) by flattening the singular-value distribution of each linear layer's gradient so that updates span a broader orthogonal subspace.

\subsection{Reducing Effective Depth via Periodic Block Freezing}
\label{subsec:depth}

In a standard Transformer with $L$ blocks, gradient updates propagate through all $L$ layers, creating a deep optimization path that is prone to catastrophic forgetting~\citep{mirzadeh2022wide}. A natural remedy is to reduce the number of trainable layers. Naively freezing early or late blocks, however, sacrifices the ability to adapt features at certain levels of the representation hierarchy. PBF addresses this by distributing a small number of trainable blocks periodically across the full depth of the network, thereby reducing the effective depth while preserving multi-level feature adaptation.

Recall that the feature extractor $\phi$ consists of $L$ Transformer blocks indexed by $\{0, 1, \dots, L{-}1\}$. PBF retains only $K$ trainable blocks ($K < L$). Assuming $K$ divides $L$, we define the stride $s = L / K$, partition the blocks into $K$ consecutive segments of length $s$, and keep only the last block of each segment trainable:
\begin{equation}
\mathcal{I}_{\mathrm{train}} = \left\{ (k+1)s - 1 \;\middle|\; k = 0,\,1,\,\dots,\,K{-}1 \right\}.
\label{eq:train_indices}
\end{equation}

Let $g_k$ denote the $k$-th trainable block, and let $h_k$ denote the composition of the $s{-}1$ frozen blocks immediately preceding $g_k$. The backbone then factorizes as
\begin{equation}
\phi = g_{K-1} \circ h_{K-1} \circ \cdots \circ g_1 \circ h_1 \circ g_0 \circ h_0.
\label{eq:backbone_factorization}
\end{equation}
Because each $h_k$ is a fixed, parameter-free transformation from the optimizer's perspective, gradient updates flow through only the $K$ trainable blocks. This reduces the effective depth from $L$ to $K$, conferring the stability benefits of a shallower architecture. Crucially, because the trainable blocks are distributed across shallow, middle, and deep portions of the network, PBF retains the ability to adapt features at multiple levels of abstraction.

Reducing the effective depth improves stability but may also reduce the plasticity available for learning new tasks. To balance these two objectives, we set $K = 3$ (corresponding to a trainable-block ratio of $K/L = 0.25$) as the default. For a standard 12-block ViT, this yields a stride of $s = 4$ and trainable indices $\mathcal{I}_{\mathrm{train}} = \{3,\,7,\,11\}$. An ablation study justifying this choice is provided in Section~\ref{subsec:ablation}, and its transferability to deeper backbones is verified in Appendix~\ref{app:scalability-generalization}.

\subsection{Expanding Effective Width via Gradient Spectral Flattening}
\label{subsec:width}

In practice, the gradient of a linear layer often exhibits a highly skewed singular-value spectrum: a few dominant singular directions capture most of the update magnitude, while the remaining directions are underutilized. When multiple tasks share these dominant directions, their weight displacements overlap, increasing the risk of cross-task interference. GSF mitigates this by flattening the gradient spectrum, redistributing the update magnitude over a larger set of orthogonal directions and thereby expanding the effective width of each layer.

For a linear layer with weight matrix $\mW \in \mathbb{R}^{m \times n}$, let $\mG = \nabla_{\mW} \mathcal{L}$ denote the gradient of the loss with respect to $\mW$. We compute the compact SVD $\mG = \mU \bm{\Sigma} \mV^\top$, where $\bm{\Sigma} = \mathrm{diag}(\sigma_1, \dots, \sigma_d)$ with $\sigma_1 \ge \cdots \ge \sigma_d \ge 0$ and $d = \min(m,n)$. Given a flattening exponent $p \in [0,1]$, GSF applies a power transformation to the singular values:
\begin{equation}
\widetilde{\mG} = \mU \, \mathrm{diag}\!\bigl(\sigma_1^{p},\,\dots,\,\sigma_d^{p}\bigr)\, \mV^\top.
\label{eq:singular_power}
\end{equation}
When $p = 1$, the original gradient is recovered; as $p$ decreases, the spectrum is progressively compressed; at $p = 0$, all non-zero singular values become equal, yielding maximum flattening.

To ensure that GSF modifies only the directional distribution of the gradient without altering its overall magnitude, we rescale $\widetilde{\mG}$ to preserve the Frobenius norm:
\begin{equation}
\mG^{*} = \widetilde{\mG} \;\frac{\|\mG\|_F}{\max(\|\widetilde{\mG}\|_F,\,\epsilon_{\text{norm}})},
\label{eq:norm_calibration}
\end{equation}
where $\epsilon_{\text{norm}} > 0$ is a small constant for numerical stability. The resulting gradient $\mG^{*}$ retains the original singular vectors but distributes the update energy more uniformly across them, effectively expanding the width of the optimization subspace without changing the layer's physical dimensions.

Computing an explicit SVD of $\mG$ at every optimization step can be expensive for large layers. In practice, GSF can be implemented more efficiently via an eigendecomposition of the smaller Gram matrix $\mG^\top \mG \in \mathbb{R}^{n \times n}$ or $\mG \mG^\top \in \mathbb{R}^{m \times m}$. Further details are provided in Appendix~\ref{app:gradient-flattening}. To progressively strengthen flattening as tasks accumulate and subspace conflicts intensify, $p$ is linearly annealed from $1$ to $0$ across the task sequence (i.e., $p_t = 1 - \frac{t-1}{T-1}$ for task $t$). When the total number of tasks $T$ is unknown in advance, a fixed exponent (e.g., $p = 0.5$ after the first task) can be directly employed with comparable performance, as shown in Appendix~\ref{app:fixed-p}.

\subsection{Training Pipeline}
\label{subsec:process}

Within SW-Tune, the PTM is continually optimized across incremental tasks. Following recent representative PTM-based CL methods~\citep{sun2025mos,wang2025integrating}, we optimize the network with a cosine-similarity cross-entropy loss and adopt the off-the-shelf post-processing head alignment from TUNA~\citep{wang2025integrating}. Both PBF and GSF are integrated into the training loop of each task. PBF restricts gradient updates to the $K$ selected Transformer blocks and the classification head, with all other parameters remaining frozen. After backpropagation but before the optimizer step, GSF replaces the gradient $\mG$ of every linear layer within the selected blocks (including attention projections and MLP layers) with its spectrally flattened counterpart $\mG^{*}$ (Eq.~\eqref{eq:norm_calibration}). The classification head is updated with original gradients.

\section{Experiments}
\label{sec:experiments}

\subsection{Experimental Setup}

\textbf{Backbones and Benchmarks.} We employ two representative ViTs as pre-trained backbones: ViT-B/16-IN1K and ViT-B/16-IN21K. Both are initially pre-trained on ImageNet-21K~\citep{ridnik2021imagenet}, while ViT-B/16-IN1K is further fine-tuned on ImageNet-1K~\citep{deng2009imagenet}. The need for CL is particularly pronounced when substantial distribution shifts exist between downstream tasks and the pre-training data. Accordingly, we select three datasets that exhibit notable domain shifts from ImageNet-21K and ImageNet-1K: ImageNet-R~\citep{hendrycks2021many}, ImageNet-A~\citep{hendrycks2021natural}, and ObjectNet~\citep{barbu2019objectnet}. Following existing studies~\citep{zhou2024continual}, we standardize each dataset to 200 classes and partition it into 10 tasks of 20 classes each, yielding three benchmarks: ImageNet-R Inc20, ImageNet-A Inc20, and ObjectNet Inc20.

\textbf{Evaluation Metrics.} We evaluate the overall CL performance using two metrics: (1) \textit{Last Accuracy (LA)}: the classification accuracy over all seen classes after completing the final task, defined as $\text{LA} = \frac{1}{T} \sum_{j=1}^T R_{T, j}$, where $R_{i, j}$ denotes the test accuracy on task $j$ after learning task $i$. (2) \textit{Average Incremental Accuracy (AIA)}: the mean accuracy across all incremental stages, defined as $\text{AIA} = \frac{1}{T} \sum_{i=1}^T \left( \frac{1}{i} \sum_{j=1}^i R_{i, j} \right)$.

\textbf{Baseline Methods.} We compare SW-Tune against seven representative PTM-based CL methods: L2P~\citep{wang2022learning}, DualPrompt~\citep{wang2022dualprompt}, CODA-Prompt~\citep{smith2023coda}, InfLoRA~\citep{liang2024inflora}, SSIAT~\citep{tan2024semantically}, MOS~\citep{sun2025mos}, and TUNA~\citep{wang2025integrating}. 

\textbf{Implementation Details.}
For SW-Tune and its ablation variants, all models are trained for $10$ epochs per task using SGD with momentum $0.9$, weight decay $10^{-4}$, and batch size $128$. The initial learning rate is set to $0.01$ and decayed via cosine annealing. For baselines, we follow their implementations and default hyperparameter configurations in the open-source library PILOT~\citep{sun2023pilot} to ensure faithful reproductions, while aligning the batch size ($128$) and epochs ($10$) with SW-Tune to ensure a fair evaluation. We report mean performance over five runs with different class orders where applicable. For analyses that are impractical to repeat across multiple orderings (e.g., performance curves and visualizations), we report results under a single class order and verify that the qualitative trends remain consistent across other orderings.

\subsection{Main Results}

\textbf{Results with ViT-B/16-IN1K.} Table~\ref{tab:main_result} presents the comparison between SW-Tune and the baselines using ViT-B/16-IN1K. SW-Tune achieves the best performance across all three datasets under both evaluation metrics. On ImageNet-R, it achieves 81.25\% LA and 85.25\% AIA, outperforming the strongest baselines by 2.49\% and 3.47\%, respectively. The advantage is even more pronounced on ImageNet-A, which exhibits the most severe domain shift, where SW-Tune reaches 65.24\% LA and 72.00\% AIA, surpassing the best competitor TUNA by 4.54\% and 4.76\%, respectively. On ObjectNet, SW-Tune retains a clear advantage, achieving 65.23\% LA and 73.01\% AIA and exceeding the strongest baseline SSIAT by 0.60\% and 1.01\%, respectively. These consistent gains highlight the effectiveness of SW-Tune under substantial domain shifts.

\begin{figure}[t]
\centering
\vspace{-4pt}
\includegraphics[width=0.96\textwidth]{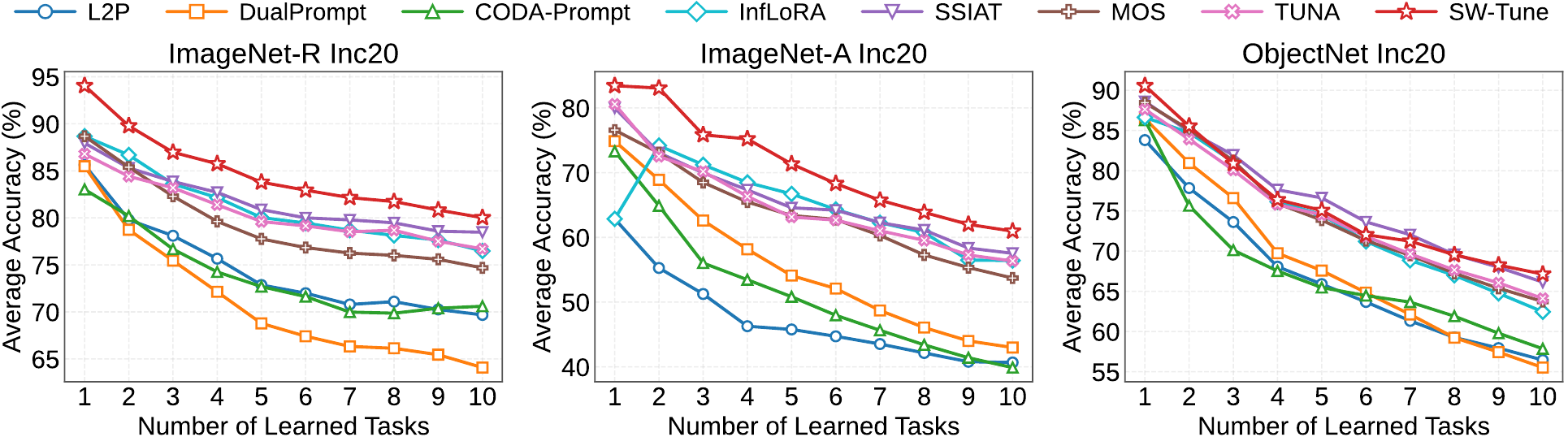}
\vspace{-8pt}
\caption{Performance curves of existing CL methods and SW-Tune using ViT-B/16-IN21K.}
\label{fig:in21k}
\vspace{-6pt}
\end{figure}

\textbf{Results with ViT-B/16-IN21K.} Figure~\ref{fig:in21k} presents the performance curves of SW-Tune and the baselines using ViT-B/16-IN21K. As the number of learned tasks grows from 1 to 10, all methods exhibit varying degrees of performance degradation. Nevertheless, SW-Tune maintains the highest accuracy at the final stage on all three datasets. In particular, it consistently outperforms all baselines at every incremental stage on ImageNet-R and ImageNet-A. These results suggest that the advantages of SW-Tune generalize across different PTM initializations.

\begin{table*}[t]
    \centering
    \vspace{-4pt}
    \caption{Performance (\%) of existing state-of-the-art CL methods and SW-Tune using ViT-B/16-IN1K. \textbf{Bold} indicates the best result; \underline{underline} denotes the second best. ``Improvement'' is the gain of SW-Tune over the strongest baseline. Mean $\pm$ standard deviation over five runs is reported.}
    \vspace{-8pt}
    \label{tab:main_result}
    \begin{tabular}{@{\hspace{2mm}}lcccccc@{\hspace{2mm}}}
        \toprule
        \multirow{2.4}*{Method} &\multicolumn{2}{c}{ImageNet-R Inc20} &\multicolumn{2}{c}{ImageNet-A Inc20} &\multicolumn{2}{c}{ObjectNet Inc20}\\
        \cmidrule(lr){2-7}
        &LA &AIA &LA &AIA &LA &AIA\\

        \midrule
        L2P &71.91\scriptsize{$\pm$0.27} &76.76\scriptsize{$\pm$0.45} &42.58\scriptsize{$\pm$0.39} &50.42\scriptsize{$\pm$1.12} &55.91\scriptsize{$\pm$0.33} &64.17\scriptsize{$\pm$1.32}\\

        DualPrompt &69.43\scriptsize{$\pm$0.51} &74.85\scriptsize{$\pm$0.18}  &45.35\scriptsize{$\pm$1.04} &54.72\scriptsize{$\pm$1.64} &53.99\scriptsize{$\pm$0.30} &62.90\scriptsize{$\pm$1.48}\\

        CODA-Prompt &73.24\scriptsize{$\pm$0.40} &77.13\scriptsize{$\pm$0.49} &45.36\scriptsize{$\pm$0.78} &57.04\scriptsize{$\pm$0.94} &56.24\scriptsize{$\pm$0.39} &65.95\scriptsize{$\pm$0.35}\\

        InfLoRA &77.74\scriptsize{$\pm$0.26} &\underline{81.78}\scriptsize{$\pm$0.57} &58.76\scriptsize{$\pm$1.41} &65.52\scriptsize{$\pm$1.43} &57.53\scriptsize{$\pm$1.30} &67.62\scriptsize{$\pm$1.28} \\

        SSIAT &\underline{78.76}\scriptsize{$\pm$0.24} &81.64\scriptsize{$\pm$0.34} &59.57\scriptsize{$\pm$0.32} &66.54\scriptsize{$\pm$1.36} &\underline{64.63}\scriptsize{$\pm$0.28}	&\underline{72.00}\scriptsize{$\pm$1.29}\\

        MOS &74.07\scriptsize{$\pm$0.36} &78.84\scriptsize{$\pm$0.43} &57.71\scriptsize{$\pm$0.55} &65.84\scriptsize{$\pm$1.00} &62.75\scriptsize{$\pm$0.30}	&70.62\scriptsize{$\pm$1.49}\\

        TUNA &78.25\scriptsize{$\pm$0.15} &81.33\scriptsize{$\pm$0.24} &\underline{60.70}\scriptsize{$\pm$0.66} &\underline{67.24}\scriptsize{$\pm$1.85} &62.36\scriptsize{$\pm$0.39} &70.07\scriptsize{$\pm$1.48}\\

        \midrule
        SW-Tune (Ours) &\textbf{81.25}\scriptsize{$\pm$0.25}	&\textbf{85.25}\scriptsize{$\pm$0.36} &\textbf{65.24}\scriptsize{$\pm$0.15}	&\textbf{72.00}\scriptsize{$\pm$1.51} &\textbf{65.23}\scriptsize{$\pm$0.41}	&\textbf{73.01}\scriptsize{$\pm$1.11} \\
        \midrule
        Improvement &+2.49 &+3.47 &+4.54 &+4.76 &+0.60 &+1.01 \\
        \bottomrule
    \end{tabular}
    \vspace{-4pt}
    \end{table*}

\textbf{Analysis of Inference Overhead.} Since SW-Tune introduces no auxiliary module, its inference requires only a single forward pass through the ViT backbone. To verify the resulting efficiency advantage, we compare the inference latency and throughput of SW-Tune against existing state-of-the-art CL methods, as reported in Table~\ref{tab:performance_comparison}. All competing methods incur additional inference overhead due to their auxiliary components. By contrast, SW-Tune, free from any auxiliary-module overhead, achieves the lowest latency (6.99\,ms) and the highest throughput (420.2\,FPS), making it well suited for latency-sensitive deployment.

\begin{table*}[htbp]
    \centering
    \vspace{-4pt}
    \caption{Comparison of inference latency and throughput across different methods. Latency is measured with batch size 1, and throughput with batch size 64. All inputs are of size $3 \times 224 \times 224$.}
    \label{tab:performance_comparison}
    \vspace{-4pt}
    \resizebox{\textwidth}{!}{
        \begin{tabular}{lcccccccc}
            \toprule
            Metric & L2P & DualP & CODA-P &InfLoRA & SSIAT & MOS & TUNA & SW-Tune \\
            \midrule
            Latency (ms) $\downarrow$ & 11.82 & 12.09 & 13.76 & 12.93 & 12.08 & 363.34 & 132.53 & \textbf{6.99} \\
            Throughput (FPS) $\uparrow$ & 197.8 & 210.8 & 213.2 & 347.6 & 398.3 & 35.8 & 36.4 & \textbf{420.2} \\
            \bottomrule
        \end{tabular}
    }
    \vspace{-4pt}
\end{table*}

\subsection{Analysis of the Stability--Plasticity Trade-off}

We further dissect the stability--plasticity trade-off through two complementary metrics. (1)~\textit{Average Optimal Accuracy (AOA)}: the mean of the best accuracy attained on each task over the entire CL process. Formally, $\text{AOA} = \frac{1}{T}\sum_{j=1}^{T}\max_{i\geq j} R_{i,j}$, where $R_{i,j}$ denotes the test accuracy on task~$j$ after learning task~$i$. A higher AOA reflects greater plasticity. (2)~\textit{Average Forgetting (AF)}: the mean accuracy drop across all preceding tasks once the final task has been learned. Formally, $\text{AF} = \frac{1}{T-1}\sum_{j=1}^{T-1}\big(\max_{j \le l < T} R_{l,j} - R_{T,j}\big)$. A lower AF indicates stronger stability. Notably, the overall performance metric LA admits the decomposition $\text{LA} = \text{AOA} - \frac{T-1}{T}\text{AF}$; given that $T=10$ in our experimental setup, this reduces to $\text{LA} = \text{AOA} - 0.9\times\text{AF}$. For conciseness, this and all subsequent analyses are conducted exclusively with ViT-B/16-IN1K.

\begin{figure}[ht]
  \centering
  \vspace{-6pt}
  \includegraphics[width=0.95\textwidth]{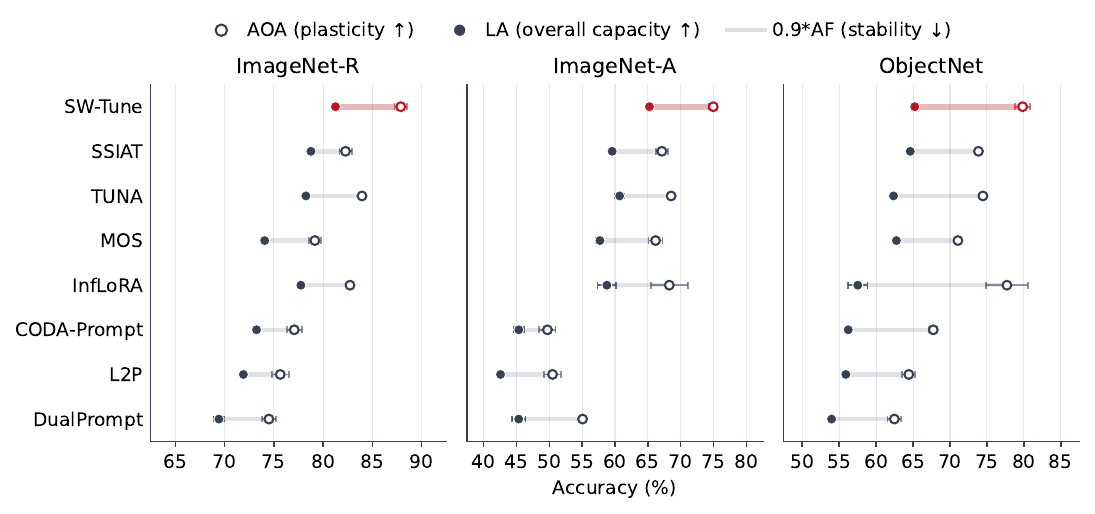}
  \vspace{-8pt}
  \caption{AOA, AF, and LA of existing CL methods and SW-Tune, averaged over five runs.}
  \label{fig:sp_tradeoff}
  \vspace{-6pt}
\end{figure}

Figure~\ref{fig:sp_tradeoff} provides a quantitative breakdown of the stability--plasticity trade-off on three benchmarks. SW-Tune exhibits a slightly higher AF yet a substantially higher AOA, indicating that it sacrifices a marginal degree of stability in exchange for a considerably larger gain in plasticity. This results in a more favorable stability--plasticity balance and, consequently, superior overall CL performance, as evidenced by its highest LA among all compared methods.

\subsection{Ablation Study}
\label{subsec:ablation}

\begin{figure}[ht]
\centering
\vspace{-6pt}
\includegraphics[width=0.96\textwidth]{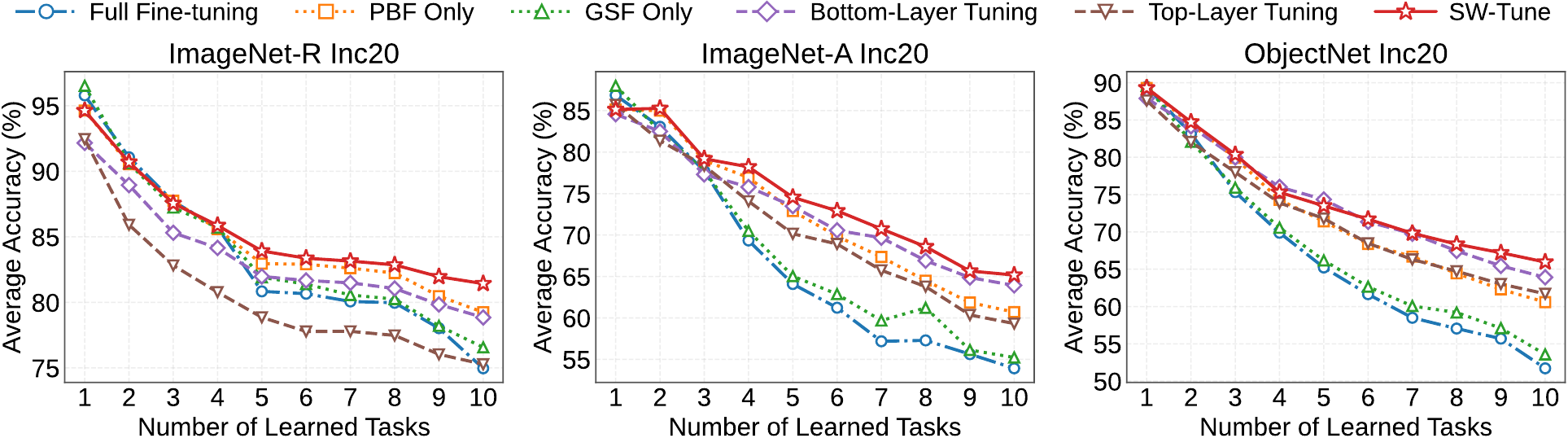}
\vspace{-8pt}
\caption{Accuracy curves of SW-Tune and its ablation variants on three CL benchmarks.}
\label{fig:ablation}
\vspace{-6pt}
\end{figure}

\textbf{Effectiveness of Each Component.}
To assess the contribution of each component, we compare SW-Tune against the following variants: \textit{Full Fine-tuning} (with neither PBF nor GSF), \textit{PBF Only}, \textit{GSF Only}, and two PBF layout variants, namely \textit{Bottom-Layer Tuning} and \textit{Top-Layer Tuning}. The former keeps only a contiguous bottom region (blocks 0--2) trainable, while the latter keeps only a contiguous top region (blocks 9--11) trainable. Figure~\ref{fig:ablation} reports the accuracy curves on three benchmarks as the number of learned classes increases. All methods exhibit accuracy decay as the task sequence lengthens, but the degree of degradation varies considerably. This comparison reveals two key findings. First, full fine-tuning suffers pronounced accuracy loss due to catastrophic forgetting. Applying either PBF or GSF alone alleviates forgetting to a moderate extent, yet their combination in SW-Tune achieves the most stable performance throughout the sequence. This confirms that the two components target different sources of forgetting and that their benefits are largely complementary. Second, SW-Tune with its periodic freezing layout $\{3,7,11\}$ outperforms both \textit{Bottom-Layer Tuning} and \textit{Top-Layer Tuning}, indicating that distributing trainable blocks across multiple depths, rather than concentrating them in a single contiguous region, yields a better stability--plasticity trade-off.

\begin{figure}[ht]
\centering
\vspace{-6pt}
\includegraphics[width=0.95\textwidth]{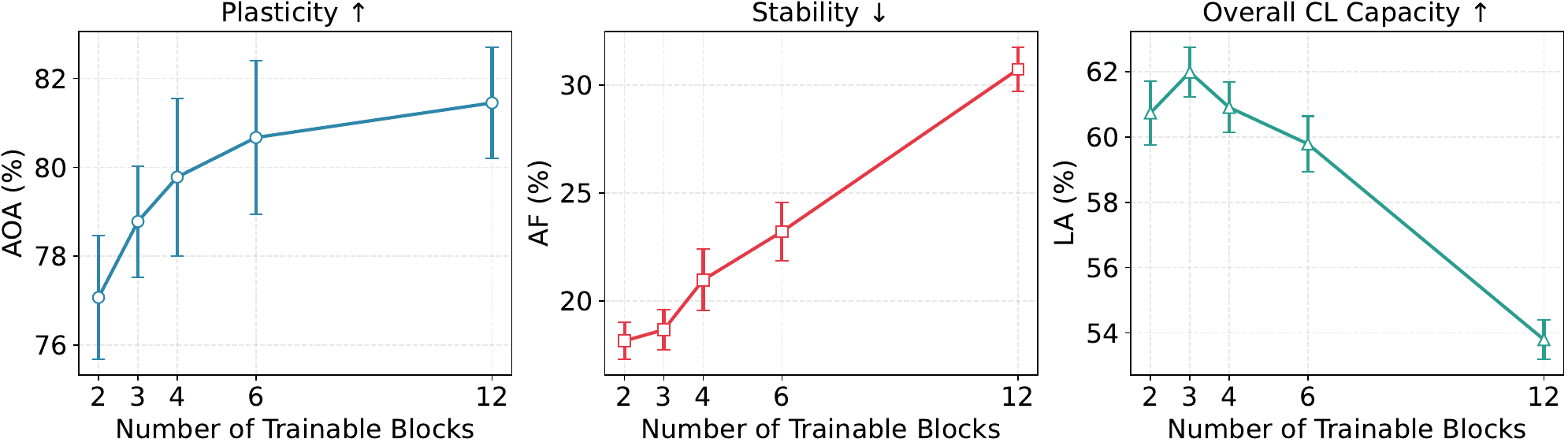}
\vspace{-8pt}
\caption{Effect of the number of trainable blocks $K$ on ImageNet-A Inc20.}
\label{fig:ablation_pbf}
\vspace{-6pt}
\end{figure}

\textbf{Impact of the Number of Trainable Blocks.} We further investigate how the number of trainable blocks, $K$, affects the stability-plasticity trade-off. We evaluate PBF with $K \in \{2, 3, 4, 6, 12\}$ on ImageNet-A Inc20, with GSF disabled. As shown in Figure~\ref{fig:ablation_pbf}, increasing $K$ monotonically improves plasticity (reflected by higher AOA), but stability degrades accordingly (reflected by higher AF). Consequently, the overall metric LA follows an inverted-U trend and reaches its peak at $K = 3$, indicating that this setting best balances the ability to learn new classes against the need to retain previously acquired knowledge. This justifies our default choice of $K = 3$.

\subsection{Mechanistic Analysis}

To understand \emph{why} SW-Tune facilitates CL, we conduct a mechanistic analysis at both the parameter and representation levels, comparing SW-Tune against full fine-tuning. We focus on three representative Transformer blocks (\textit{Block~3}, \textit{Block~7}, and \textit{Block~11}) in the ImageNet-A Inc20 setting. Let $M_i$ denote the model after completing tasks $1, \ldots, i$, with $M_0$ the initial pre-trained model and $W_i$ its corresponding weight parameters.

\begin{figure}[t]
\centering
\vspace{-6pt}
\includegraphics[width=0.96\textwidth]{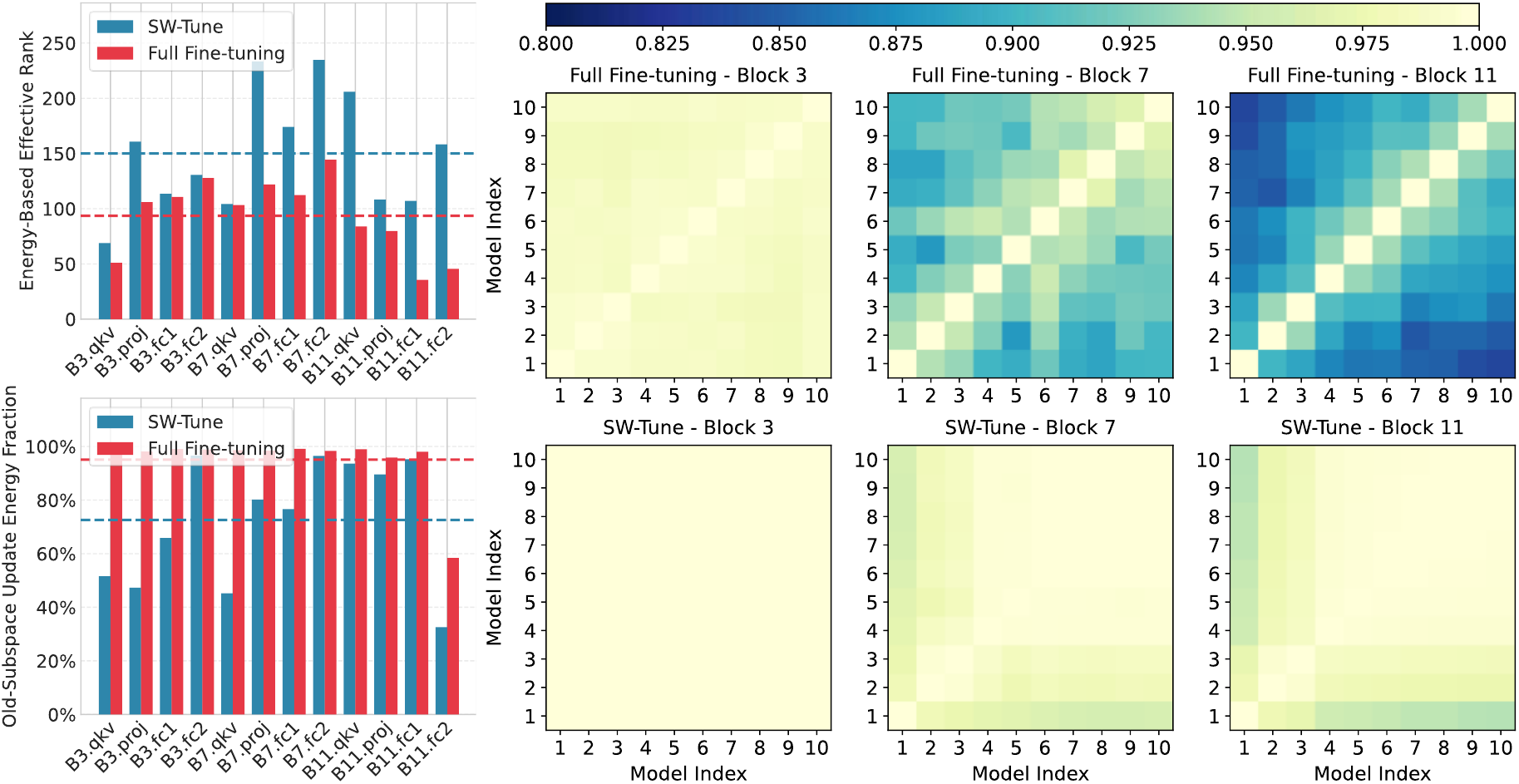}
\vspace{-8pt}
\caption{\textbf{Left:} Energy-based effective rank of the cumulative weight update (top) and update energy fraction in old-feature subspaces averaged over tasks (bottom). Dashed lines denote means across the $12$ weight matrices. \textbf{Right:} Pairwise CKA similarity heatmaps across the $10$ model checkpoints.}
\label{fig:stab_ana}
\vspace{-8pt}
\end{figure}

\textbf{Parameter-Level Analysis.}
We first examine the spectral and subspace properties of weight updates across the linear layers of Blocks~3, 7, and 11 via two complementary metrics (formal definitions and component-wise ablations are in Appendix~\ref{app:mech-analysis}).
(1)~\textit{Energy-based effective rank of the cumulative update.} Given singular values $\{\sigma_i\}$ of $\Delta W = W_{10} - W_0$, we normalize the squared spectrum as $q_i = \sigma_i^2 / \sum_j \sigma_j^2$ and compute $\exp(-\sum_i q_i \log q_i)$. Higher values indicate that update energy is spread across more effective singular directions rather than collapsing into a few dominant modes.
(2)~\textit{Old-subspace update energy fraction.} Motivated by existing studies~\citep{saha2021gradient,wang2021training}, we measure the fraction of each task update's Frobenius energy falling into the dominant old-task feature subspace. Before task $t > 1$, we form an orthonormal basis $\mM_{\mathrm{old}}$ from the leading eigenvectors explaining $99\%$ of the uncentered input second-moment energy over prior tasks, and compute $\|D_t \mM_{\mathrm{old}}\|_F^2 / \|D_t\|_F^2$ for $D_t = W_t - W_{t-1}$ averaged over all tasks. Lower values indicate less update energy perturbing important old-task directions.
As shown in Figure~\ref{fig:stab_ana}~(Left), SW-Tune consistently yields a higher energy-based effective rank and a lower old-subspace update energy fraction than full fine-tuning, showing that it disperses updates across a broader subspace and away from dominant old-task feature directions to mitigate cross-task interference.

\textbf{Representation-Level Analysis.}
We further assess representation stability using Centered Kernel Alignment (CKA)~\citep{kornblith2019similarity}. For every pair of checkpoints $(M_i, M_j)$ with $i, j \in \{1, \ldots, 10\}$, we compute the CKA similarity of their intermediate features at each block, yielding a $10 \times 10$ heatmap (Figure~\ref{fig:stab_ana}, Right). Higher CKA values indicate less representational drift over the course of CL. As expected, deeper blocks exhibit greater drift under both methods. Nevertheless, SW-Tune consistently preserves substantially higher CKA similarity than full fine-tuning at every depth. This confirms that SW-Tune more effectively retains shared representations across incremental tasks, enabling adaptation to new tasks with minimal disruption to previously acquired features and thus achieving a better stability--plasticity balance.

\subsection{Comparison with SLCA}

\begin{figure}[t]
\centering
\vspace{-6pt}
\includegraphics[width=0.95\textwidth]{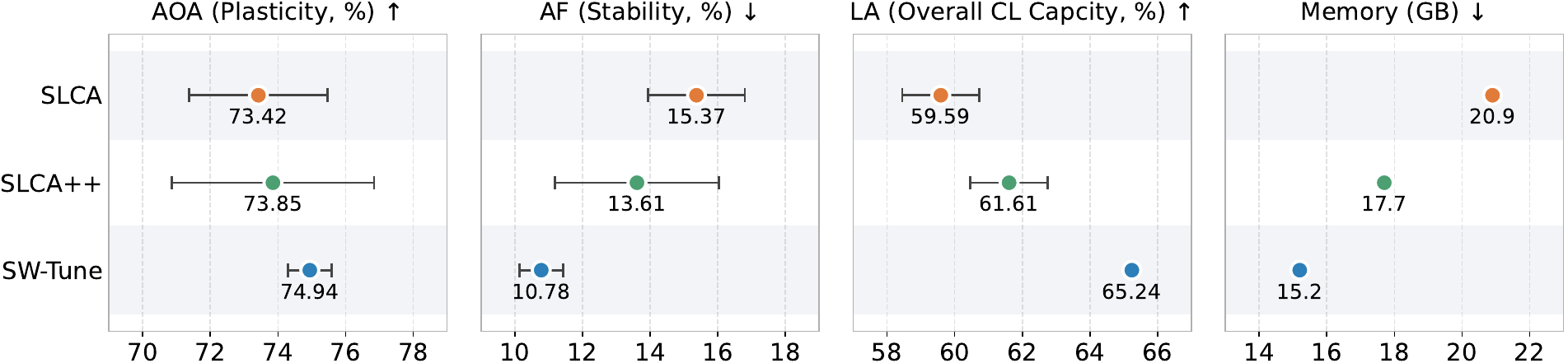}
\vspace{-8pt}
\caption{AOA, AF, LA, and training-time GPU memory consumption of SW-Tune and SLCA variants, averaged over five runs with different class orders.}
\label{fig:c_slca}
\vspace{-8pt}
\end{figure}

While the methods compared above adopt the mainstream freezing-based paradigm, SLCA~\citep{zhang2023slca} takes a different route by fine-tuning the backbone with selectively lowered learning rates to mitigate catastrophic forgetting. Since both SW-Tune and SLCA fall under the backbone fine-tuning paradigm yet differ fundamentally in mechanism, a direct comparison is warranted. We conduct this comparison on ImageNet-A (Figure~\ref{fig:c_slca}). Both SLCA and its enhanced variant SLCA++~\citep{zhang2024slca++} exhibit limited plasticity (AOA of 73.42\% and 73.85\%) while still suffering considerable forgetting (AF of 15.37\% and 13.61\%), yielding an LA of only 59.59\% and 61.61\%, respectively. In contrast, SW-Tune improves both axes simultaneously: with an AOA of 74.94\% and an AF of 10.78\%, it surpasses SLCA++ by 1.09 and 2.83 percentage points on the two metrics, respectively, resulting in an LA of 65.24\% that exceeds SLCA++ by 3.63 points. Notably, these gains arise from concurrent improvements in both plasticity and stability, indicating that SW-Tune expands the stability--plasticity Pareto frontier beyond what learning-rate adjustment alone can achieve. As an additional practical advantage, SW-Tune is more memory-efficient during training, consuming 15.2\,GB of GPU memory compared to 17.7\,GB for SLCA++ and 20.9\,GB for SLCA.

\subsection{Comparison with Null-Space Continual Learning Methods}
\label{subsec:nullspace}

Null-space CL methods such as GPM~\citep{saha2021gradient} and Adam-NSCL~\citep{wang2021training} mitigate cross-task interference by projecting updates onto subspaces orthogonal to historical task representations, whereas GSF transforms only the current gradient without storing historical subspace statistics. To compare them under a unified setting, we evaluate vanilla SGD, GSF (SW-Tune), and GPM and NSCL on ImageNet-A Inc20, all sharing PBF and SGD (momentum $0.9$). For the projection methods, the full SGD candidate update (including momentum) is projected at each step, denoted as GPM-SGD and NSCL-SGD.

As shown in Table~\ref{tab:nullspace_comparison}, both projection methods and GSF substantially reduce forgetting (AF) relative to vanilla SGD. Although GPM-SGD and NSCL-SGD attain lower AF via hard projection, they constrain plasticity on new tasks (AOA of 71.25\% and 70.91\%). Conversely, GSF retains much higher plasticity (AOA of 75.58\%) while also significantly reducing forgetting, achieving the best overall CL performance (LA of $65.17\%$ and AIA of $74.55\%$). Moreover, GSF does not require projection state, whereas GPM-SGD and NSCL-SGD maintain $73.00$\,MiB and $384.75$\,MiB of historical state, respectively.

\begin{table*}[htbp]
    \centering
    \vspace{-6pt}
    \caption{Comparison of GSF with adapted null-space projection methods under a shared PBF and SGD (momentum $0.9$) setting on ImageNet-A Inc20.}
    \label{tab:nullspace_comparison}
    \vspace{-6pt}
    \resizebox{1\textwidth}{!}{
    \begin{tabular}{lccccc}
        \toprule
        Update Rule (with PBF) & LA (\%) $\uparrow$ & AIA (\%) $\uparrow$ & AF (\%) $\downarrow$ & AOA (\%) $\uparrow$ & Historical Projection State (MiB) $\downarrow$ \\
        \midrule
        Vanilla SGD & 60.70 & 72.32 & 19.82 & \textbf{78.54} & \textbf{0} \\
        GPM-SGD & 64.85 & 73.85 & 7.12 & 71.25 & 73.00 \\
        NSCL-SGD & 64.54 & 73.61 & \textbf{7.07} & 70.91 & 384.75 \\
        GSF (SW-Tune) & \textbf{65.17} & \textbf{74.55} & 11.56 & 75.58 & \textbf{0} \\
        \bottomrule
    \end{tabular}
    }
    \vspace{-6pt}
\end{table*}

\section{Conclusion}
\label{sec:conclusion}

In this work, we revisited the prevalent freezing-based paradigm for CL with PTMs, which mitigates forgetting at the expense of plasticity and often introduces additional inference overhead. To overcome these limitations, we proposed SW-Tune, which fine-tunes the backbone without auxiliary modules by reshaping the optimization subspace of PTMs toward an effectively shallower and wider configuration. Extensive experiments demonstrate that SW-Tune substantially outperforms existing state-of-the-art methods while adding no inference overhead. We hope this work encourages further research on principled optimization strategies for CL with foundation models.

\textbf{Limitations.} Although SW-Tune introduces no inference overhead, it incurs a slightly higher training cost compared to several existing methods (Appendix~\ref{app:training-overhead}). Moreover, extending SW-Tune beyond classification to broader downstream tasks remains an important direction for future work.

\subsection*{AI Use Statement}
In this work, generative AI tools were utilized exclusively for assisting with initial language proofreading and LaTeX template formatting. All core conceptual ideas, theoretical derivations, algorithm designs, code implementations, and experimental formulations were independently conceived, verified, and authored by the researchers. The authors take full responsibility for the entirety of the content, claims, and formulations presented in this paper.

\subsection*{Ethics Statement}
This research focuses on foundational machine learning algorithms. All datasets used are standard, publicly available academic benchmarks. The proposed method does not generate harmful content, involve sensitive personal data, or introduce societal bias.

\subsection*{Reproducibility Statement}
To ensure reproducibility, comprehensive implementation details are provided in Sections~\ref{sec:method} and~\ref{sec:experiments}. Code is available at \url{https://github.com/byyx666/SW-Tune}.

\bibliography{ref}
\bibliographystyle{iclr2027_conference}

\newpage
\appendix
\section{Appendix}
\label{sec:appendix}

\subsection{Experiment Details}

We use seeds 1993, 1994, 1995, 1996, and 1997 to determine the class order for the five runs; for single-run experiments, we use seed 1993. Further details can be found in the code (\url{https://github.com/byyx666/SW-Tune}). All experiments are conducted on a server equipped with eight NVIDIA RTX 3090 GPUs and two Intel Xeon Platinum 8160 CPUs, and each experiment is run on a single GPU.

\subsection{Justification of Benchmark Selection}

To further motivate our choice of evaluation benchmarks, we examine the zero-shot performance of the pre-trained backbone across a diverse set of datasets. Specifically, we report the performance of ViT-B/16-IN21K on seven widely used benchmarks using SimpleCIL~\citep{zhou2024revisiting}, which relies entirely on the frozen pre-trained features without any learning process. The results are summarized in Table~\ref{tab:result_zs}.

\begin{table*}[ht]
    \caption{Zero-shot performance of ViT-B/16-IN21K via SimpleCIL across multiple datasets. All results are sourced from~\citep{zhou2024revisiting}.}
    \label{tab:result_zs}
    \centering
    \resizebox{\textwidth}{!}{
    \begin{tabular}{lccccccc}
        \toprule
        & CIFAR100 & CUB & OmniBench & VTAB & ImageNet-R & ImageNet-A & ObjectNet \\
        \midrule
        LA (\%) & 81.26 & 86.73 & 73.15 & 84.38 & 53.59 & 54.55 & 49.44 \\
        \bottomrule
    \end{tabular}
    }
\end{table*}

As shown, the PTM achieves strong zero-shot accuracy on datasets whose visual distributions closely align with ImageNet-21K, such as CIFAR100~\citep{krizhevsky2009learning} (81.26\%), CUB~\citep{wah2011caltech} (86.73\%), OmniBench~\citep{zhang2022benchmarking} (73.15\%), and VTAB~\citep{zhai2019large} (84.38\%). In these cases, the pre-trained representations already generalize well to the downstream tasks, leaving limited room for CL to provide additional gains. In contrast, the performance drops substantially on ImageNet-R~\citep{hendrycks2021many} (53.59\%), ImageNet-A~\citep{hendrycks2021natural} (54.55\%), and ObjectNet~\citep{barbu2019objectnet} (49.44\%), all of which exhibit notable domain shifts from the standard ImageNet-21K pre-training data. These degraded results indicate that the frozen pre-trained features fail to capture the distributional characteristics of these datasets, creating a genuine need for the model to acquire new knowledge through CL.

\subsection{Efficient Computation of Gradient Spectral Flattening}
\label{app:gradient-flattening}

We derive the GSF operator used in the main text and describe how to compute it efficiently from the eigendecomposition of a Gram matrix, avoiding an explicit singular-value decomposition of the gradient. The key observation is that the singular vectors of $\mG$ are eigenvectors of the Gram matrices $\mG^\top\mG$ or $\mG\mG^\top$, and the corresponding eigenvalues are the squared singular values of $\mG$.

For a gradient matrix $\mG \in \mathbb{R}^{m \times n}$, let $d = \min(m,n)$, and write its reduced singular value decomposition as
\begin{equation}
    \mG = \mU \bm{\Sigma} \mV^\top,
\end{equation}
where $\mU \in \mathbb{R}^{m \times d}$ and $\mV \in \mathbb{R}^{n \times d}$ have orthonormal columns, and $\bm{\Sigma} = \mathrm{diag}(\sigma_1,\dots,\sigma_d)$ with $\sigma_1 \ge \cdots \ge \sigma_d \ge 0$.

\paragraph{Tall case ($m \ge n$).}
Here $d = n$. We form the Gram matrix $\mA = \mG^\top \mG \in \mathbb{R}^{n \times n}$, whose eigendecomposition is
\begin{equation}
    \mA = \mV \bm{\Sigma}^2 \mV^\top = \mV \bm{\Lambda} \mV^\top,
\end{equation}
where $\bm{\Lambda} = \mathrm{diag}(\lambda_1,\dots,\lambda_d)$ and $\lambda_i = \sigma_i^2$. For a given power $p \in [0,1]$, we define the flattening operator as
\begin{equation}
    \mM = \mV \bm{\Lambda}^{\frac{p-1}{2}} \mV^\top
        = \mV \bm{\Sigma}^{p-1} \mV^\top.
    \label{eq:flattening_tall}
\end{equation}
Right-multiplying $\mG$ by $\mM$ gives
\begin{equation}
    \widetilde{\mG}
    = \mG \mM
    = \mU \bm{\Sigma} \mV^\top \mV \bm{\Sigma}^{p-1} \mV^\top
    = \mU \bm{\Sigma}^p \mV^\top.
\end{equation}
This is exactly the singular-value power transformation in Eq.~\eqref{eq:singular_power}.

\paragraph{Wide case ($m < n$).}
Now $d = m$. We form the Gram matrix $\mA = \mG \mG^\top \in \mathbb{R}^{m \times m}$, whose eigendecomposition is
\begin{equation}
    \mA = \mU \bm{\Sigma}^2 \mU^\top = \mU \bm{\Lambda} \mU^\top,
\end{equation}
where the eigenvectors are the left singular vectors $\mU$, and the eigenvalues are again $\lambda_i = \sigma_i^2$. The flattening operator is
\begin{equation}
    \mM = \mU \bm{\Lambda}^{\frac{p-1}{2}} \mU^\top
        = \mU \bm{\Sigma}^{p-1} \mU^\top.
    \label{eq:flattening_wide}
\end{equation}
Left-multiplying $\mG$ by $\mM$ gives
\begin{equation}
    \widetilde{\mG}
    = \mM \mG
    = \mU \bm{\Sigma}^{p-1} \mU^\top \mU \bm{\Sigma} \mV^\top
    = \mU \bm{\Sigma}^p \mV^\top.
\end{equation}
Thus, this case also implements the same transformation $\sigma_i \mapsto \sigma_i^p$.

Therefore, both cases implement the singular-value power transformation without explicitly computing the full SVD of $\mG$. In practice, we compute $\mM$ from the eigendecomposition of the smaller Gram matrix, namely $\mG^\top\mG$ if $m \ge n$ and $\mG\mG^\top$ otherwise. Before raising the eigenvalues to the power $(p-1)/2$, we clamp them to a small positive constant to avoid numerical instability caused by zero or near-zero eigenvalues. The resulting matrix $\mM$ is applied to $\mG$ from the appropriate side, and the output is rescaled to preserve the original Frobenius norm as described in Eq.~\eqref{eq:norm_calibration}, with a small stability constant $\epsilon_{\text{norm}}$.

\subsection{Training Overhead and Scalability Analysis}
\label{app:training-overhead}

To evaluate the training overhead of SW-Tune, we compare the total training time and peak GPU memory consumption of different methods on ImageNet-A Inc20 under a unified timing protocol. In addition to ViT-B/16-IN1K (measured on an NVIDIA RTX 3090 GPU), we evaluate how the training cost scales to the larger 24-block ViT-L/16-IN1K backbone (measured on an NVIDIA RTX PRO 6000 GPU). As shown in Table~\ref{tab:training_overhead}, on ViT-B, SW-Tune takes $887$\,s, which is at the median level among existing methods. Notably, when scaled to ViT-L, SW-Tune requires only $1226$\,s, approaching the fastest methods, demonstrating that its training cost scales favorably to larger backbones. In terms of GPU memory on ViT-B, SW-Tune consumes $15.2$\,GB, which is also at the median level among existing methods.

\begin{table*}[htbp]
    \centering
    \caption{Training time (s) on ViT-B and ViT-L and peak GPU memory (GB) on ViT-B for ImageNet-A Inc20. Lower is better for all metrics.}
    \label{tab:training_overhead}
    \resizebox{\textwidth}{!}{
        \begin{tabular}{lcccccccccc}
            \toprule
            Metric & L2P & DualP & CODA-P &InfLoRA & SSIAT & MOS & TUNA & SLCA & SLCA++ & SW-Tune \\
            \midrule
            Time on ViT-B (s) $\downarrow$ 
            & 652 & 615 & 675 &1055 & 750 & 842 & 1021 & 923 & 928 & 887 \\
            Time on ViT-L (s) $\downarrow$ 
            & 1356 & 1275 & 1240 &1580 & 1208 & 1529 & 1591 & 1533 & 1546 & 1226 \\
            Memory on ViT-B (GB) $\downarrow$ 
            & 16.0 & 13.2 & 19.5 & 13.6 & 15.2 & 12.0 & 15.2 & 20.9 & 17.7 & 15.2 \\
            \bottomrule
        \end{tabular}
    }
\end{table*}

To further dissect where the training time of SW-Tune is spent, Table~\ref{tab:training_breakdown} reports the component-wise runtime breakdown on ImageNet-A Inc20 for both ViT-B and ViT-L. Most of the training time is devoted to core forward/backward training ($44.55\%$ on ViT-B and $55.62\%$ on ViT-L) and post-training head alignment ($43.52\%$ on ViT-B and $26.35\%$ on ViT-L), whereas the Gram-matrix eigendecomposition in GSF accounts for only $6.35\%$ on ViT-B and $10.07\%$ on ViT-L. Moreover, because SW-Tune eliminates auxiliary-module overhead at inference time ($6.99$\,ms per image on ViT-B), its modest extra training time on ViT-B is quickly amortized during deployment. As shown in Table~\ref{tab:inference_offset}, the additional training time of SW-Tune on ViT-B is completely offset after processing at most $53{,}334$ inference images (against DualPrompt).

\begin{table}[htbp]
    \centering
    \begin{minipage}[t]{0.46\textwidth}
        \centering
        \caption{Component-wise runtime breakdown of SW-Tune on ImageNet-A Inc20.}
        \label{tab:training_breakdown}
        \begin{tabular}{lcc}
            \toprule
            Component & ViT-B & ViT-L \\
            \midrule
            Core Training & 44.55\% & 55.62\% \\
            Head Alignment & 43.52\% & 26.35\% \\
            GSF & 6.35\% & 10.07\% \\
            Other & 5.58\% & 7.96\% \\
            \bottomrule
        \end{tabular}
    \end{minipage}
    \hfill
    \begin{minipage}[t]{0.51\textwidth}
        \centering
        \caption{Inference volume (batch size 1) required on ViT-B to offset SW-Tune's extra training time.}
        \label{tab:inference_offset}
        \resizebox{\textwidth}{!}{
        \begin{tabular}{lccc}
            \toprule
            Method & Train (s) & Latency (ms) & Offset Images \\
            \midrule
            SW-Tune & 887 & 6.99 & -- \\
            L2P & 652 & 11.82 & 48,655 \\
            DualPrompt & 615 & 12.09 & 53,334 \\
            CODA-P & 675 & 13.76 & 31,315 \\
            InfLoRA & 1055 & 12.93 & 0 \\
            SSIAT & 750 & 12.08 & 26,916 \\
            MOS & 842 & 363.34 & 127 \\
            TUNA & 1021 & 132.53 & 0 \\
            \bottomrule
        \end{tabular}
        }
    \end{minipage}
\end{table}

\subsection{Sensitivity to the Flattening Schedule and Unknown Task-Stream Length}
\label{app:fixed-p}

In Section~\ref{subsec:width}, the flattening exponent $p$ follows a linear annealing schedule $p_t = 1 - \frac{t-1}{T-1}$, which assumes the total number of tasks $T$ is known. When the task-stream length $T$ is unknown in advance, this schedule can be replaced by a simple fixed exponent, namely $p = 0.5$ for all subsequent tasks ($t > 1$) while keeping $p = 1$ for the first task. Table~\ref{tab:fixed_p} compares this $T$-agnostic fixed-$p$ setting against the original linear schedule and the baseline without GSF ($p = 1$, i.e., PBF only) across five runs. The fixed $p = 0.5$ setting performs on par with (and even slightly better than) the linear annealing schedule on all three benchmarks, and both substantially outperform the variant without GSF. This confirms that the performance gain primarily stems from applying GSF itself rather than relying on prior knowledge of $T$.

\begin{table*}[htbp]
    \centering
    \caption{Comparison of the linear annealing schedule ($p: 1 \rightarrow 0$) and the $T$-agnostic fixed-$p$ schedule ($p = 0.5$ for $t > 1$) using ViT-B/16-IN1K over five runs.}
    \label{tab:fixed_p}
    \resizebox{\textwidth}{!}{
    \begin{tabular}{lcccccc}
        \toprule
        \multirow{2.4}*{Schedule} & \multicolumn{2}{c}{ImageNet-R Inc20} & \multicolumn{2}{c}{ImageNet-A Inc20} & \multicolumn{2}{c}{ObjectNet Inc20} \\
        \cmidrule(lr){2-7}
        & LA & AIA & LA & AIA & LA & AIA \\
        \midrule
        Without GSF (fixed $p=1$; PBF only) & 79.53\scriptsize{$\pm$0.40} & 84.40\scriptsize{$\pm$0.34} & 61.99\scriptsize{$\pm$0.76} & 70.45\scriptsize{$\pm$1.37} & 59.39\scriptsize{$\pm$0.70} & 70.47\scriptsize{$\pm$1.06} \\
        Linear schedule ($p: 1 \rightarrow 0$) & 81.25\scriptsize{$\pm$0.25} & 85.25\scriptsize{$\pm$0.36} & 65.24\scriptsize{$\pm$0.15} & 72.00\scriptsize{$\pm$1.51} & 65.23\scriptsize{$\pm$0.41} & 73.01\scriptsize{$\pm$1.11} \\
        Fixed $p=0.5$ ($p=1$ for task 1) & \textbf{81.36}\scriptsize{$\pm$0.20} & \textbf{85.27}\scriptsize{$\pm$0.19} & \textbf{66.20}\scriptsize{$\pm$0.37} & \textbf{72.73}\scriptsize{$\pm$1.59} & \textbf{65.74}\scriptsize{$\pm$0.53} & \textbf{74.16}\scriptsize{$\pm$1.21} \\
        \bottomrule
    \end{tabular}
    }
\end{table*}

\subsection{Generalization to Larger Backbones and Multimodal Tasks}
\label{app:scalability-generalization}

\textbf{Scaling to ViT-L/16-IN1K.} To examine whether our default choice of trainable blocks transfers to deeper architectures without re-tuning, we keep the trainable-block ratio fixed at $K/L = 0.25$ and evaluate SW-Tune on the 24-block ViT-L/16-IN1K ($K = 6$) on ImageNet-A Inc20. As shown in Table~\ref{tab:vit_l_results}, SW-Tune achieves $72.15\%$ LA and $79.95\%$ AIA, outperforming the strongest baselines by $4.74$ and $4.13$ percentage points, respectively. This demonstrates that the depth ratio $K/L = 0.25$ serves as an effective default across model scales.

\textbf{Generalization to Multimodal Continual Question Answering (MLLM-CL).} To further evaluate SW-Tune beyond natural-image classification, we conduct experiments on a four-task subset of the multimodal continual learning benchmark MLLM-CL~\citep{zhao2025mllm} using LLaVA-v1.5-7B~\citep{liu2023visual}, again retaining $K/L = 0.25$ without replay data. The model sequentially learns Remote Sensing, Medical, Autonomous Driving, and Science tasks. Table~\ref{tab:mllm_cl} reports the performance on each domain after learning all four tasks. Note that MR-LoRA~\citep{zhao2025mllm} relies on an inference-time LLM-based routing mechanism to select task-specific modules and is thus orthogonal to our training-stage optimization. Among all methods that operate on the training process without inference-time LLM routing, SW-Tune achieves the highest performance across all four domains, confirming its generalizability to diverse visual domains and multimodal question answering.

\begin{table}[htbp]
    \centering
    \begin{minipage}[t]{0.4\textwidth}
        \centering
        \caption{Performance (\%) on ImageNet-A Inc20 using ViT-L/16-IN1K.}
        \label{tab:vit_l_results}
        \begin{tabular}{lcc}
            \toprule
            Method & LA & AIA \\
            \midrule
            L2P & 58.13 & 66.43 \\
            DualPrompt & 57.14 & 65.59 \\
            CODA-Prompt & 55.04 & 66.01 \\
            InfLoRA & 65.37 & 72.44 \\
            MOS & 65.96 & 73.56 \\
            SSIAT & \underline{67.41} & 75.69 \\
            TUNA & 67.15 & \underline{75.82} \\
            \midrule
            SW-Tune (Ours) & \textbf{72.15} & \textbf{79.95} \\
            \midrule
            Improvement & +4.74 & +4.13 \\
            \bottomrule
        \end{tabular}
    \end{minipage}
    \hfill
    \begin{minipage}[t]{0.58\textwidth}
        \centering
        \caption{Performance on MLLM-CL~\citep{zhao2025mllm} with LLaVA-v1.5-7B ($K/L=0.25$). $^\dagger$MR-LoRA uses inference-time LLM routing.}
        \label{tab:mllm_cl}
        \resizebox{\textwidth}{!}{
        \begin{tabular}{lcccc}
            \toprule
            Method & Remote Sensing & Medical & Auto.\ Driving & Science \\
            \midrule
            MR-LoRA$^\dagger$ & \textit{81.06} & \textit{65.68} & \textit{54.17} & \textit{56.11} \\
            \midrule
            LoRA-FT & 75.12 & 45.56 & 38.46 & 49.44 \\
            O-LoRA & 76.60 & 44.87 & 40.57 & 50.58 \\
            MoELoRA & 76.87 & 43.79 & 32.81 & 48.67 \\
            CL-MoE & 71.02 & 48.04 & 37.70 & \underline{50.28} \\
            HiDe & 75.43 & 44.91 & 38.33 & 46.44 \\
            SEFE & \underline{77.83} & \underline{47.70} & 43.01 & 49.04 \\
            DISCO & 76.11 & 45.76 & \underline{49.26} & 49.23 \\
            \midrule
            SW-Tune (Ours) & \textbf{79.86} & \textbf{58.87} & \textbf{53.35} & \textbf{54.27} \\
            \bottomrule
        \end{tabular}
        }
    \end{minipage}
\end{table}

\subsection{Justification for the Shallow-and-Wide Interpretation of PBF and GSF}
\label{app:shallow-wide-justification}

Although SW-Tune does not alter the physical depth or width of the PTM, PBF and GSF are designed to reproduce two key optimization properties observed in physically shallower and wider architectures: enhanced representation stability (quantified by CKA) and higher spectral diversity of parameter updates (quantified by energy-based effective rank). To verify this connection against genuinely shallower and wider architectures, we conduct controlled comparisons across the Swin Transformer family~\citep{liu2021swin} on ImageNet-A Inc20: (1) comparing Swin-S ($24$ blocks, initial width $96$) with the physically shallower Swin-T ($12$ blocks, initial width $96$) under identical initial width; and (2) comparing Swin-S ($24$ blocks, initial width $96$) with the physically wider Swin-L ($24$ blocks, initial width $192$) under identical block depth.

Table~\ref{tab:swin_arch_justification} reports the CKA similarity and energy-based effective rank averaged over the final block of each stage. Compared with Swin-S, the physically shallower Swin-T exhibits substantially higher representation stability (CKA of $0.9063$ vs.\ $0.8391$, $+0.0672$), whereas the physically wider Swin-L exhibits higher spectral update diversity (energy-based effective rank of $43.61$ vs.\ $36.40$, $+7.21$). Crucially, applying SW-Tune to Swin-S without changing its physical architecture produces analogous gains along both axes simultaneously, raising CKA to $0.8923$ ($+0.0532$) and energy-based effective rank to $49.87$ ($+13.47$). This provides direct empirical support for interpreting PBF and GSF as optimization-level counterparts to shallow-and-wide network geometry.

\begin{table*}[htbp]
    \centering
    \caption{Comparison of physical depth/width scaling in Swin Transformers and optimization-level modulation via SW-Tune on ImageNet-A Inc20. Metrics are averaged over the last block of each stage.}
    \label{tab:swin_arch_justification}
    \resizebox{1\textwidth}{!}{
    \begin{tabular}{lcccc}
        \toprule
        Model & Total Blocks & Initial Width & CKA $\uparrow$ & Energy-Based Effective Rank $\uparrow$ \\
        \midrule
        Swin-S (Full FT) & 24 & 96 & 0.8391 & 36.40 \\
        Swin-T (Full FT, Shallower) & \textbf{12} & 96 & 0.9063 (\textbf{+0.0672}) & 42.01 \\
        Swin-L (Full FT, Wider) & 24 & \textbf{192} & 0.8999 & 43.61 (\textbf{+7.21}) \\
        \midrule
        Swin-S + \textbf{SW-Tune} & 24 & 96 & 0.8923 (\textbf{+0.0532}) & 49.87 (\textbf{+13.47}) \\
        \bottomrule
    \end{tabular}
    }
\end{table*}

\subsection{Extended Ablation Studies}
\label{app:extended-ablation}

\textbf{Five-Run Component Ablations.} To complement the single-order accuracy curves in Figure~\ref{fig:ablation}, Table~\ref{tab:ablation_five_runs} reports the five-run mean $\pm$ standard deviation and mean paired improvements of SW-Tune over Full Fine-tuning, PBF Only, and GSF Only under identical training and head-alignment settings. Both PBF and GSF individually improve over full fine-tuning across all three benchmarks, and combining them in SW-Tune yields substantial further gains (e.g., $+11.45\%$ LA over Full Fine-tuning, $+3.25\%$ over PBF Only, and $+8.76\%$ over GSF Only on ImageNet-A Inc20).

\textbf{Evaluation Without Head Alignment.} As noted in Section~\ref{subsec:process}, post-processing head alignment is a standard step shared across recent methods~\citep{tan2024semantically,sun2025mos,wang2025integrating,liang2024inflora}. To isolate the contribution of SW-Tune's backbone optimization from head alignment, Table~\ref{tab:no_head_alignment} compares SW-Tune with SSIAT, MOS, and TUNA on ImageNet-A Inc20 when head alignment is removed from all methods. SW-Tune continues to outperform the strongest baseline TUNA by $3.76\%$ in LA and $4.64\%$ in AIA, confirming that its advantage arises from the proposed shallow-wide optimization.

\begin{table*}[htbp]
    \centering
    \caption{Five-run performance (\%) of component ablation variants and mean paired gains of SW-Tune using ViT-B/16-IN1K. All variants use the same head alignment.}
    \label{tab:ablation_five_runs}
    \resizebox{\textwidth}{!}{
    \begin{tabular}{lcccccc}
        \toprule
        \multirow{2.4}*{Variant} & \multicolumn{2}{c}{ImageNet-R Inc20} & \multicolumn{2}{c}{ImageNet-A Inc20} & \multicolumn{2}{c}{ObjectNet Inc20} \\
        \cmidrule(lr){2-7}
        & LA & AIA & LA & AIA & LA & AIA \\
        \midrule
        Full Fine-tuning & 75.43\scriptsize{$\pm$0.54} & 82.72\scriptsize{$\pm$0.54} & 53.79\scriptsize{$\pm$0.60} & 65.27\scriptsize{$\pm$1.05} & 51.93\scriptsize{$\pm$0.77} & 65.08\scriptsize{$\pm$0.97} \\
        PBF Only & 79.53\scriptsize{$\pm$0.40} & 84.40\scriptsize{$\pm$0.34} & 61.99\scriptsize{$\pm$0.76} & 70.45\scriptsize{$\pm$1.37} & 59.39\scriptsize{$\pm$0.70} & 70.47\scriptsize{$\pm$1.06} \\
        GSF Only & 76.79\scriptsize{$\pm$0.45} & 83.18\scriptsize{$\pm$0.54} & 56.48\scriptsize{$\pm$1.08} & 66.44\scriptsize{$\pm$1.02} & 53.76\scriptsize{$\pm$0.59} & 66.03\scriptsize{$\pm$1.00} \\
        SW-Tune (PBF + GSF) & \textbf{81.25}\scriptsize{$\pm$0.25} & \textbf{85.25}\scriptsize{$\pm$0.36} & \textbf{65.24}\scriptsize{$\pm$0.15} & \textbf{72.00}\scriptsize{$\pm$1.51} & \textbf{65.23}\scriptsize{$\pm$0.41} & \textbf{73.01}\scriptsize{$\pm$1.11} \\
        \midrule
        Gain over Full Fine-tuning & +5.82 & +2.53 & +11.45 & +6.73 & +13.30 & +7.93 \\
        Gain over PBF Only & +1.72 & +0.85 & +3.25 & +1.55 & +5.84 & +2.54 \\
        Gain over GSF Only & +4.46 & +2.07 & +8.76 & +5.56 & +11.47 & +6.98 \\
        \bottomrule
    \end{tabular}
    }
\end{table*}

\begin{table}[htbp]
    \centering
    \caption{Comparison on ImageNet-A Inc20 without post-processing head alignment.}
    \label{tab:no_head_alignment}
    \begin{tabular}{lcc}
        \toprule
        Method (w/o Head Alignment) & LA (\%) & AIA (\%) \\
        \midrule
        SSIAT & 50.28\scriptsize{$\pm$0.73} & 59.75\scriptsize{$\pm$0.88} \\
        MOS & 44.85\scriptsize{$\pm$2.48} & 55.30\scriptsize{$\pm$2.06} \\
        TUNA & \underline{52.58}\scriptsize{$\pm$1.22} & \underline{60.82}\scriptsize{$\pm$1.53} \\
        SW-Tune (Ours) & \textbf{56.34}\scriptsize{$\pm$0.57} & \textbf{65.46}\scriptsize{$\pm$1.74} \\
        \bottomrule
    \end{tabular}
\end{table}

\subsection{Extended Mechanistic Definitions and Component-Level Analysis}
\label{app:mech-analysis}

\textbf{Definitions of Parameter-Level Diagnostic Metrics.} Let $\mathcal{L}$ denote the set of $12$ linear weight matrices ($\{\texttt{qkv}, \texttt{proj}, \texttt{fc1}, \texttt{fc2}\}$ in Blocks~3, 7, and 11).
\begin{enumerate}[leftmargin=*, topsep=2pt, itemsep=2pt]
    \item \textit{Energy-based effective rank:} For a linear module $\ell \in \mathcal{L}$, let $\mA_\ell = \mW_{\ell, T} - \mW_{\ell, 0} \in \mathbb{R}^{d_{\mathrm{out}} \times d_{\mathrm{in}}}$ be the cumulative weight update after all $T=10$ tasks, with singular values $\sigma_1 \ge \dots \ge \sigma_k \ge 0$, $k = \min(d_{\mathrm{out}}, d_{\mathrm{in}})$. We normalize the squared singular values into an energy distribution $q_{\ell, i} = \sigma_i^2 / \sum_{j=1}^k \sigma_j^2 = \sigma_i^2 / \|\mA_\ell\|_F^2$ and define the energy-based effective rank via Shannon entropy (with $0\log 0 := 0$):
    \begin{equation}
        r_{\mathrm{energy}}(\mA_\ell) = \exp\!\left( -\sum_{i=1}^k q_{\ell, i} \log q_{\ell, i} \right), \qquad \bar{r}_{\mathrm{energy}} = \frac{1}{|\mathcal{L}|} \sum_{\ell \in \mathcal{L}} r_{\mathrm{energy}}(\mA_\ell).
    \end{equation}
    This quantity satisfies $1 \le r_{\mathrm{energy}}(\mA_\ell) \le \mathrm{rank}(\mA_\ell) \le k$ and equals the classical entropy effective rank~\citep{roy2007effective} applied to the Gram matrix $\mA_\ell^\top \mA_\ell$.

    \item \textit{Old-subspace update energy fraction:} Before learning task $t \in \{2, \dots, T\}$, we extract module-input tokens $\vx_{\ell, t-1}^{(j, i, n)} \in \mathbb{R}^{d_{\mathrm{in}}}$ on checkpoint $M_{t-1}$ across all previous tasks $j \in \{1, \dots, t-1\}$, test images $i \in \mathcal{D}_j^{\mathrm{test}}$, and tokens $n \in \{1, \dots, N_{\ell, i}\}$, and compute the equally weighted uncentered second moment:
    \begin{equation}
        \mC_{\ell, t}^{\mathrm{old}} = \frac{1}{t-1} \sum_{j=1}^{t-1} \frac{1}{|\mathcal{D}_j^{\mathrm{test}}|} \sum_{i \in \mathcal{D}_j^{\mathrm{test}}} \frac{1}{N_{\ell, i}} \sum_{n=1}^{N_{\ell, i}} \vx_{\ell, t-1}^{(j, i, n)} \bigl(\vx_{\ell, t-1}^{(j, i, n)}\bigr)^\top = \mV \, \mathrm{diag}(\lambda_1, \dots, \lambda_{d_{\mathrm{in}}}) \mV^\top,
    \end{equation}
    with $\lambda_1 \ge \dots \ge \lambda_{d_{\mathrm{in}}} \ge 0$. Retaining the smallest number of leading eigenvectors $r_{\ell, t}$ that capture at least $\tau = 99\%$ of the input feature energy ($\sum_{k=1}^{r_{\ell, t}} \lambda_k / \sum_{k=1}^{d_{\mathrm{in}}} \lambda_k \ge 0.99$), we form the orthonormal basis $\mM_{\ell, t}^{\mathrm{old}} = [\vv_1, \dots, \vv_{r_{\ell, t}}]$. Given the actual task weight increment $\mD_{\ell, t} = \mW_{\ell, t} - \mW_{\ell, t-1}$, the fraction of update energy falling into the dominant old-feature subspace is
    \begin{equation}
        \rho_{\ell, t}^{\mathrm{old}} = \frac{\|\mD_{\ell, t} \mM_{\ell, t}^{\mathrm{old}}\|_F^2}{\|\mD_{\ell, t}\|_F^2}, \qquad \bar{\rho}_\ell^{\mathrm{old}} = \frac{1}{T-1} \sum_{t=2}^T \rho_{\ell, t}^{\mathrm{old}}, \qquad \bar{\rho}^{\mathrm{old}} = \frac{1}{|\mathcal{L}|} \sum_{\ell \in \mathcal{L}} \bar{\rho}_\ell^{\mathrm{old}}.
    \end{equation}
\end{enumerate}

\textbf{Spectral Concentration vs.\ Forgetting.} To directly test the link between gradient concentration and catastrophic forgetting, we keep PBF fixed and vary the fixed flattening exponent $p \in \{1, 0.7, 0.5, 0.3\}$ on ImageNet-A Inc20. As shown in Table~\ref{tab:p_concentration}, stronger spectral flattening (smaller $p$) monotonically increases the energy-based effective rank from $57.65$ to $197.29$ while reducing forgetting (AF) from $19.82\%$ to $8.96\%$, confirming that dispersing update energy across more singular directions directly mitigates forgetting.

\textbf{Component-Level Mechanistic Breakdown.} Table~\ref{tab:mech_ablation_four} extends the CKA and spectral diagnostics to all four component configurations (Full Fine-tuning, GSF Only, PBF Only, and SW-Tune). The results cleanly disentangle the roles of the two components: PBF accounts for the vast majority of the improvement in representation stability (raising CKA in Block~11 from $0.8367$ to $0.9099$), whereas GSF drives the expansion in energy-based effective rank ($93.54 \to 188.48$ without PBF; $57.65 \to 149.98$ with PBF) and substantially reduces the old-subspace update energy fraction (from $\sim\!95\%$ to $\sim\!72\%$). Thus, PBF stabilizes representations along the depth, while GSF redirects update energy away from dominant old-task feature subspaces.

\begin{table}[htbp]
    \centering
    \begin{minipage}[t]{0.36\textwidth}
        \centering
        \caption{Effect of flattening strength $p$ on spectral diversity and forgetting on ImageNet-A Inc20.}
        \label{tab:p_concentration}
        \resizebox{\textwidth}{!}{
        \begin{tabular}{lcc}
            \toprule
            Setting & Eff.\ Rank $\uparrow$ & AF (\%) $\downarrow$ \\
            \midrule
            $p=1$ (w/o GSF) & 57.65 & 19.82 \\
            $p=0.7$ & 144.32 & 16.08 \\
            $p=0.5$ & 175.24 & 9.51 \\
            $p=0.3$ & \textbf{197.29} & \textbf{8.96} \\
            \bottomrule
        \end{tabular}
        }
    \end{minipage}
    \hfill
    \begin{minipage}[t]{0.62\textwidth}
        \centering
        \caption{Mechanistic metrics across all four ablation variants on ImageNet-A Inc20.}
        \label{tab:mech_ablation_four}
        \resizebox{\textwidth}{!}{
        \begin{tabular}{lccccc}
            \toprule
            Method & CKA B3 $\uparrow$ & CKA B7 $\uparrow$ & CKA B11 $\uparrow$ & Eff.\ Rank $\uparrow$ & Old-Subspace Fraction $\downarrow$ \\
            \midrule
            Full FT & 0.9894 & 0.9015 & 0.8367 & 93.54 & 95.06\% \\
            GSF Only & 0.9866 & 0.8950 & 0.8435 & \textbf{188.48} & \textbf{71.73\%} \\
            PBF Only & 0.9997 & 0.9322 & 0.9099 & 57.65 & 95.24\% \\
            SW-Tune & \textbf{0.9999} & \textbf{0.9602} & \textbf{0.9442} & 149.98 & 72.58\% \\
            \bottomrule
        \end{tabular}
        }
    \end{minipage}
\end{table}

\subsection{Comparison with Additional Baselines}
\label{app:more-baselines}

Table~\ref{tab:more_baselines} compares SW-Tune with additional recent PTM-based CL methods on ViT-B/16-IN1K, including RanPAC~\citep{mcdonnell2024ranpac}, EASE~\citep{zhou2024expandable}, APER with adapter~\citep{zhou2024revisiting}, and ACL~\citep{lu2026adapt} combined with the strongest baseline SSIAT. Note that ACL introduces a plug-and-play pre-continual adaptation stage before the core CL process and is therefore orthogonal to SW-Tune. Across all three benchmarks, SW-Tune achieves the highest LA and AIA.

\begin{table*}[htbp]
    \centering
    \caption{Comparison (\%) with additional PTM-based CL baselines using ViT-B/16-IN1K over five runs.}
    \label{tab:more_baselines}
    \resizebox{\textwidth}{!}{
    \begin{tabular}{lcccccc}
        \toprule
        \multirow{2.4}*{Method} & \multicolumn{2}{c}{ImageNet-R Inc20} & \multicolumn{2}{c}{ImageNet-A Inc20} & \multicolumn{2}{c}{ObjectNet Inc20} \\
        \cmidrule(lr){2-7}
        & LA & AIA & LA & AIA & LA & AIA \\
        \midrule
        RanPAC & 76.07\scriptsize{$\pm$0.85} & 81.18\scriptsize{$\pm$0.94} & 58.16\scriptsize{$\pm$0.46} & 66.73\scriptsize{$\pm$1.47} & 63.79\scriptsize{$\pm$0.12} & 71.98\scriptsize{$\pm$1.47} \\
        EASE & 68.32\scriptsize{$\pm$0.24} & 74.34\scriptsize{$\pm$0.75} & 48.89\scriptsize{$\pm$0.42} & 58.03\scriptsize{$\pm$1.20} & 55.14\scriptsize{$\pm$0.33} & 64.23\scriptsize{$\pm$1.64} \\
        APER w/ Adapter & 67.25\scriptsize{$\pm$1.21} & 73.13\scriptsize{$\pm$1.54} & 49.22\scriptsize{$\pm$0.03} & 58.37\scriptsize{$\pm$1.17} & 55.52\scriptsize{$\pm$0.22} & 64.12\scriptsize{$\pm$1.40} \\
        SSIAT + ACL & \underline{79.13}\scriptsize{$\pm$0.22} & \underline{82.80}\scriptsize{$\pm$0.33} & \underline{63.91}\scriptsize{$\pm$0.39} & \underline{69.84}\scriptsize{$\pm$1.42} & \underline{65.22}\scriptsize{$\pm$0.26} & \underline{72.95}\scriptsize{$\pm$1.24} \\
        \midrule
        SW-Tune (Ours) & \textbf{81.25}\scriptsize{$\pm$0.25} & \textbf{85.25}\scriptsize{$\pm$0.36} & \textbf{65.24}\scriptsize{$\pm$0.15} & \textbf{72.00}\scriptsize{$\pm$1.51} & \textbf{65.23}\scriptsize{$\pm$0.41} & \textbf{73.01}\scriptsize{$\pm$1.11} \\
        \bottomrule
    \end{tabular}
    }
\end{table*}

\end{document}

%% file: math_commands.tex
\usepackage{amsmath,amsfonts,bm}

\def\eqref#1{equation~\ref{#1}}

\def\1{\bm{1}}

\def\vv{{\bm{v}}}

\def\vx{{\bm{x}}}

\def\mA{{\bm{A}}}

\def\mC{{\bm{C}}}
\def\mD{{\bm{D}}}

\def\mG{{\bm{G}}}

\def\mM{{\bm{M}}}

\def\mU{{\bm{U}}}
\def\mV{{\bm{V}}}
\def\mW{{\bm{W}}}

\DeclareMathAlphabet{\mathsfit}{\encodingdefault}{\sfdefault}{m}{sl}
\SetMathAlphabet{\mathsfit}{bold}{\encodingdefault}{\sfdefault}{bx}{n}

